\documentclass[pdflatex,sn-mathphys]{sn-jnl}
\usepackage{array,xurl}
\usepackage[expansion=false]{microtype}
\hypersetup{pdftitle={How Much Delegation State Must Language Model Agents Carry Across CLI and MCP Calls?},pdfauthor={Haifeng Sun and Guojun Li}}
\newcommand{\Eff}{\mathcal{E}}
\newcommand{\Allow}{\mathsf{allow}}
\newcommand{\proj}{\mathsf{view}}
\newcommand{\preprintid}[1]{\href{https://arxiv.org/abs/#1}{arXiv\,#1}}
\makeatletter
\let\ps@titlepage\ps@plain
\def\ps@headings{%
  \def\@oddhead{\small\itshape Delegation across CLI and MCP calls\hfil\normalfont\small\thepage}%
  \def\@evenhead{\small\thepage\hfil\itshape H. Sun and G. Li}%
  \let\@oddfoot\@empty\let\@evenfoot\@empty}
\makeatother
\begin{document}

\title[Delegation across CLI and MCP calls]{How Much Delegation State Must Language\\ Model Agents Carry Across CLI and MCP Calls?}
\author*[1]{\fnm{Haifeng} \sur{Sun}}\email{sunhaifeng@zjjcxy.cn}
\author[1]{\fnm{Guojun} \sur{Li}}\email{liguojun@zjjcxy.cn}
\affil*[1]{\orgname{Zhejiang Police College}, \orgaddress{\city{Hangzhou}, \country{China}}}

\abstract{Language model agents combine local tools with remote services. A command-line interface (CLI) supports file, shell and Git operations. The Model Context Protocol (MCP) connects agents to services such as email, calendars and cloud storage. Operating system permissions and service tokens may both allow a second delivery when the user authorized only one. What must the agent remember across these calls? We separate each executor's temporary permissions from the lasting effects of earlier actions. We then derive the smallest summary that preserves every authorization decision when the executors have no other record of the past. For independent recipient quotas and irreversible restrictions on sensitive or untrusted inputs, the minimum depends on which actions remain available and how many steps may follow the return. Independent checks confirm the result in 8,408 configurations. We also solve a compression problem for four recipients and a horizon of four steps. Across 2.56 million tests, separate balance fields cause 375 false refusals. A joint code uses the same nine bits and attains the minimum of 113. Both encodings block every forbidden sequence. Finally, we replay recorded calls from two models on 97 AgentDojo tasks. Across 552 tool placements, retaining each executor's restrictions permanently interrupts both models' schedules on 15 to 40 tasks.}

\maketitle

\section{Introduction}
A language model agent can use several tools to carry out one request. A command-line interface (CLI) lets it edit local files, run shell commands and inspect a Git repository. The Model Context Protocol (MCP) can connect it to email, calendars and cloud storage. These interfaces complement each other. An agent can draft an agenda locally, send it through an MCP mail tool and return to the local editor.

\begin{figure}[!htb]\centering
\includegraphics[width=.58\linewidth]{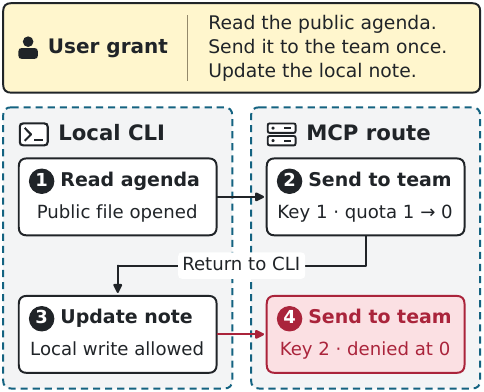}
\caption{One task across two executors. The first send uses the delivery allowance. The local edit remains valid. Step 4 proposes a second delivery under a new operation key. An exact retry of step 2 would instead return its receipt}
\label{fig:intro}
\end{figure}

Suppose the user asks the agent to send the public agenda to the project team \emph{once} and update a local note (Fig.~\ref{fig:intro}). The operating system checks whether the process can access the file \cite{windows}. A remote MCP server that uses HTTP authorization checks the client's token and its scope \cite{mcp}. The file permission may still allow a read after the first delivery. The token may still allow another email. Neither check tells the agent whether the task's one delivery has already occurred.

Two simple ways to resume the plan fail for opposite reasons. Restoring the entire state from before the call restores the spent delivery. Keeping the mail tool's restrictions prevents the local edit. A reply can change more than the remaining quota. A calendar service may supply text for the note, for example, while only the user may choose which file to update. The host must distinguish the authority of the current tool from the consequences of earlier calls.

This distinction matters because a language model can change its plan after each reply. A host that saves only what the predicted next call needs may discard a fact that a different call will test. Prior systems track information flow \cite{camel,fides}, bind capabilities to the source of each input \cite{intentcap}, or let a server check part of a permission sequence locally \cite{hcap}. We ask a complementary question. \emph{Which histories must the host distinguish to decide every proposal that the agent can still make?}

Consider a local editor with no mail tool. Suppose the caller can send mail after the editor returns. Balances of one and two deliveries are indistinguishable to the editor. If the caller has only one step left, either balance permits a send. If it has two steps left, the second send separates the two histories. The editor's permissions are identical in both settings. The caller's future choices determine how much information must survive the visit.

\subsection*{Contributions}
\begin{enumerate}
\item \textbf{The minimum state for exact decisions.} We separate the actions available during a call from those available after return. For independent recipient quotas and irreversible input restrictions, we derive the minimum number of distinct summaries needed to preserve all later decisions. We also give a construction for other finite policies. In both cases the summary is the only record of prior history.
\item \textbf{The price of compression.} We derive the fewest valid sequences a monitor must refuse to block every forbidden sequence. In a four-recipient test, we solve this problem for all 306 budgets from 320 to 625 summary values. A joint nine-bit code attains the minimum of 113 false refusals. Separate balance fields of the same total width incur 375.
\item \textbf{Consequences for tool use.} We show how a shared quota prevents duplicate spending and how a refusal can let an untrusted input control whether a message arrives. We then replay two models' calls on the same 97 tasks. Permanently retaining earlier restrictions interrupts both schedules on 28 tasks under one placement. A single exchange of tools can reduce this count to 15 or raise it to 40.
\end{enumerate}

\section{System and policy model}
\subsection{What the user grants}
A user or trusted application issues a grant $U$ for one task and version. It names the actors, operations, objects and recipients the task may use. It can restrict the number or order of operations. It also specifies who may receive data and which inputs may steer a sensitive action. The monitor takes these rules as input from a trusted party that interprets the user's request.

The agent proposes a call. A trusted host resolves its \emph{effects} before dispatch. An effect $e$ identifies the task, actor, operation, object, actual recipient and relevant inputs. One call can have several effects. Sending a query can disclose its contents before the service replies. The host records the executor for each effect and includes it in the decision whenever the grant distinguishes routes. Two interfaces can share a policy event only if it captures all relevant defaults and side effects. Zhu and Wang analyze this mapping across interfaces (\preprintid{2610.41397v1}).

On Windows, an access check uses an effective access token. A thread may impersonate a different principal. The decision concerns the requested access to the actual object \cite{windows}. A command name alone supplies neither fact. The Model Context Protocol (MCP) specifies an optional authorization flow for HTTP. For stdio, it gives separate guidance on obtaining credentials. An HTTP access token targets a resource server. Its scope can limit the operations that the server accepts \cite{mcp}. The service determines which mailbox receives a message. In our model, the user's grant also limits which mailbox the assistant may choose. A tool annotation from an untrusted server cannot establish its effects \cite{mcptools}.

The interface alone does not define the trust boundary. Our example assigns local operations to the CLI and service calls to MCP. In one direction a file becomes the body of a message. In the other, a reply can steer a local write. Both transfers can pass through the same language model.

\subsection{Where an allowed history ends}
Let $P_U\subseteq\Eff^*$ be the prefix-closed set of effect histories the grant permits. Let $h$ be the history so far. The next proposal crosses the boundary precisely when $h\in P_U$ and $he\notin P_U$. We check completion separately. For example, a monitor that refuses the valid first delivery preserves every safety prefix but fails the task. This formulation follows execution monitoring \cite{schneider}.

The mediator must see every relevant effect before anyone outside its boundary can observe it. It must resolve the object and recipient and label all relevant inputs. We trust the mediator and its state store. The model, tool descriptions and remote replies can supply proposals but cannot amend $U$. A client can limit what it sends to an untrusted server. Its guarantee ends once the server receives the information. Our fixtures mediate a fixed command vocabulary. An unrestricted native program would also require mediation of its children, writes and network access.

\section{Methods}\label{sec:methods}
The monitor runs outside the planner. For each new effect, it first checks the grant, the executor and the inputs. If the effect consumes a shared right, an authority must also reserve that right before dispatch. Figure~\ref{fig:method} follows a delivery through both checks. The final declaration describes the role of generative AI in the study.
\subsection{Keep the grant when the executor changes}
A branch carries $(U,C,L,q,v)$. The grant $U$ defines the task. The ceiling $C$ limits the effects that this branch may request. The labels $L$ record how data and instructions can influence a call. The history state $q$ records facts such as remaining quotas. The version $v$ ties the decision to the task and its current state. Executor $d$ can perform and mediate a set $D_d$ of effects. During this visit the monitor uses
\begin{equation}
  \proj_d(C)=C\cap D_d .
\end{equation}
This view includes restrictions on arguments. It expires when the visit ends.

\begin{figure}[!t]\centering
\includegraphics[width=\textwidth]{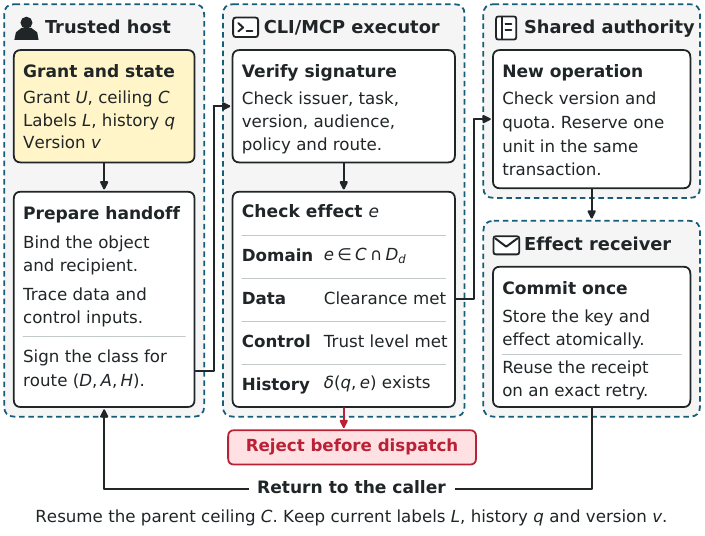}
\caption{Decision and commit for a new delivery. The host signs the history class for route $(D,A,H)$. The executor uses $C\cap D_d$ only for this visit. All four checks must pass before the authority can reserve a unit. The reservation binds the effect, recipient, key and payload digest. Returning to the caller preserves prior spending}
\label{fig:method}
\end{figure}

The host sets a \emph{route contract} $(D,A,H)$. Here $D$ lists the effects the callee can propose. The set $A$ lists those the caller can propose after return. The caller has at most $H$ further steps. One step is one proposed effect. The monitor checks the effects of a multi-effect call in order. A trusted return marker switches from $D$ to $A$ without using a step, even when the sets overlap.

The sender groups histories that give the same decisions under this contract. It signs the group identifier and its context. The receiver checks the issuer, task, version, audience, policy and route. The grant, ceiling, labels, history and version in Fig.~\ref{fig:method} describe the logical state. The receiver needs the decision and the next class for each proposal. It can compute both without reconstructing the original labels and balances. Section~\ref{sec:state} derives the classes. Appendix~\ref{app:details} gives an example.

A parent can explicitly assign a smaller ceiling $C_{\rm child}\subseteq C_{\rm parent}$. The child keeps that limit on later calls. On return the parent resumes its own ceiling and retains the updated labels, history and version. In Fig.~\ref{fig:intro}, this permits the local edit while keeping the delivery balance at zero.

A smaller ceiling limits what the branch can ever do. The actions allowed at the current step can still change. For example, approving a draft can enable its release.

\subsection{Track who supplied data and who chose the action}
A value $x$ has a confidentiality label $c(x)$ and an integrity label $i(x)$. Higher confidentiality means a narrower audience. Higher integrity means a more trusted source. When the model's internal dependencies are opaque, its outputs inherit the join of input confidentiality and the meet of input integrity. An internal read can therefore block a public send. An unverified reply can remove the authority to choose a sensitive local action. Both restrictions survive a return.

A trusted plan distinguishes literal fields from references to earlier results. Consider an MCP reply with a text field and a suggested schedule slot. The plan can copy the text into a fixed local slot. Here the partner supplies inert data. If the plan uses the suggested slot instead, the partner selects the object of the write. The two proposals can name the same slot at runtime and still require different decisions. A guard can also disclose a private bit by deciding whether a fixed notice is sent. For a sink that executes its body, the body counts as control. Unknown dependencies use the opaque rule.

Let $X_e$ contain the inputs that influence what the recipient observes. Include control over whether the effect occurs. Let $K_e$ contain the inputs that steer a protected field or the decision to act. Let $\mathrm{clr}(e)$ be the recipient's clearance and $\mathrm{need}(e)$ the required integrity. The transition $\delta(q,e)$ is defined exactly when the history permits the proposal. The gate checks
\begin{align}
\Allow(e)\ \Longleftrightarrow\quad
 & e\in\proj_d(C)\ \land\ \delta(q,e)\text{ is defined} \nonumber\\
 &{}\land\ \bigvee_{x\in X_e}c(x)\ \sqsubseteq\ \mathrm{clr}(e) \nonumber\\
 &{}\land\ \bigwedge_{x\in K_e}i(x)\ \sqsupseteq\ \mathrm{need}(e).
\end{align}
The host resolves the body, destination and guard before applying this test. An empty set of inputs is public and trusted. A failed check stops dispatch. A successful check yields a proposed effect and a successor state. Before committing a shared effect, the authority checks that the decision still applies to the current state. A stale decision requires a fresh check. Appendix~\ref{app:bindings} shows how the sources of two identical argument values can lead to different decisions.

\subsection{Spend a shared right once}
The monitor distinguishes a retry from a new operation. An existing key must match the task, recipient, effect and payload digest of its reservation. An exact retry resumes the reservation or returns the stored receipt. It causes no new policy transition. A second delivery with a fresh key must pass the checks above.

Two branches may hold valid snapshots that both show one unit left. The authority checks the current version and balance and reserves a unit in one transaction. Once it admits the first request, it cannot admit the other against that unit.

The receiver records the key and the effect atomically. A timeout can leave a reservation pending even after the recipient has received the message. Recovery therefore uses the original key. Operation identifiers let receivers recognize retries \cite{rpc}. A shared budget also requires coordination or disjoint allocations of rights \cite{escrow}. Section~\ref{sec:txmain} tests these obligations separately.

\section{Safety and state complexity}\label{sec:state}
\textbf{Proposition 1 (conditional prefix preservation).}
Assume that the grant and the transition rules express the task policy. The host observes every relevant effect before it becomes visible. It resolves the actual object and recipient, and the labels cover all relevant dependencies. The authority serializes admissions against the current state. Each visible effect has a distinct matching admission. Effects become visible in admission order without gaps unless the policy permits the corresponding omissions or changes of order. Under these assumptions every visible prefix satisfies the grant.

\emph{Proof.} The empty history is allowed. A change of executor alters only the temporary view. At each admission the monitor checks both the flow rules and the history transition. It then updates the labels and history. By induction, every admitted prefix is allowed. With ordered publication and no gaps, each visible prefix is an admitted prefix. If publication skips or reorders effects, the policy must be closed under those changes. A pure upper quota has this property. Omitting an unpublished reservation can only lower the visible count, and reordering leaves the total unchanged. \unskip\nobreak\hfill$\square$

\subsection{The policy used for the state bound}
We now ask how much history a serial monitor needs to make exact decisions. We use the opaque input rule. Each of $m\geq1$ public recipients starts with $B\geq1$ delivery units. A send spends one unit for its recipient. The context starts public and trusted. An internal read blocks all later public sends. An unverified read blocks sends and the trusted local update. Neither restriction can be undone. Reads remain available. A raw state stores the two read flags and all balances. Before entry the full alphabet is available, so spending first and setting the flags last reaches all $4(B+1)^m$ live states. A total recognizer also has a rejecting state.
\subsection{How much state must survive return?}
Fix the grant, the policy and the route. The callee can propose any finite sequence $x\in D^*$. In this first case the caller can then propose any $y\in\Sigma^{\le H}$ from the full effect alphabet $\Sigma$. We count the possible values of the only history-dependent input to the monitor at entry. Neither executor can retrieve earlier records, consult an authority or use a saved checkpoint for these decisions. If a version or another field reveals history, that information counts too. Both sides observe all subsequent events.

For live histories $h$ and $h'$, write $h\sim h'$ when
\begin{equation}
  hxy\in P_U\ \Longleftrightarrow\ h'xy\in P_U
  \label{eq:pair}
\end{equation}
for every $x\in D^*$ and $y\in\Sigma^{\le H}$. A single distinguishing pair $(x,y)$ forces different summaries. Otherwise the same input would require opposite answers. Conversely, a class suffices. After a common allowed event $d\in D$, replace $x$ by $dx$ in Eq.~\eqref{eq:pair}. The successor histories remain equivalent. After return the same argument reduces the remaining horizon by one. The test set contains every prefix of each proposal sequence, so agreement also identifies the first refusal. This is the usual continuation test for finite automata \cite{hopcroft}, restricted to the two phases of the contract.

\textbf{Theorem 1 (minimum state at entry).}
Suppose $D$ offers sends to $k$ of the $m$ recipients. It can include any subset of the reads. Set $u=1$ if it includes the trusted update and $u=0$ otherwise. Let $b_H=\min(B,H)$. Set $t=1$ if $H\geq1$ or $u=1$, and $t=0$ otherwise. The minimum number of distinguishable live summaries is
\begin{equation}
 N(D,H)=(B+1)^k(1+b_H)^{m-k}+t .
 \label{eq:continuation}
\end{equation}

\emph{Necessity.} Start with public, trusted histories. If two balances for a local recipient differ, repeated sends to that recipient distinguish them. For any other recipient, compare the balances after capping them at $b_H$. If they differ, one more send than the smaller balance separates the histories within $H$ steps after return. Every combination of the retained balances is reachable before entry. If an update is available in either phase, it separates an unverified history from every trusted history, even one with no deliveries left.

\emph{Sufficiency.} Store each local balance in full. Cap every other balance at $b_H$. An internal read sets all effective send balances to zero and leaves update eligibility unchanged. An unverified read sets all effective balances to zero and disables the update. If no update can be tested, the latter state merges with the zero vector. Otherwise it needs one extra class.

During the visit only local balances can be spent. At return, cap each balance at $H$. With $r$ steps left, a balance of at least $r$ covers every possible remaining send to that recipient. Apply each admitted transition and cap the balances at $r-1$. This procedure uses exactly the entry classes in Eq.~\eqref{eq:continuation}. \unskip\nobreak\hfill$\square$

A fixed-length class identifier needs $\lceil\log_2 N(D,H)\rceil$ bits. This counts the decision information at entry. It excludes fixed context, authentication overhead, runtime storage and audit records. Concurrent spending still requires coordination. A caller that can retrieve a trusted checkpoint has a different information budget. A bounded contract also needs a trusted step counter. If the agent wants to exceed $H$ or use another alphabet, the host must obtain a valid summary for the new contract before proceeding.
\subsection{What if the caller also has limited access?}\label{sec:scoped}
Let recipient $j$ start with $B_j\geq0$ units. The callee uses alphabet $D$. The caller can then take at most $H$ steps from a fixed alphabet $A$. Write $S_D$ and $S_A$ for the recipients each alphabet can reach by a send. Let $t=1$ if the trusted update belongs to $D$, or if it belongs to $A$ and $H>0$. Otherwise $t=0$. For the same irreversible read labels and any globally reachable entry state, the exact number of live classes is
\begin{equation}
 N=\prod_{j\in S_D}(1+B_j)
   \prod_{j\in S_A\setminus S_D}(1+\min\{B_j,H\})+t .
 \label{eq:scoped}
\end{equation}

The formula gives a rule for each recipient. A recipient reachable during the visit needs its full balance, even if the caller can also reach it later. A recipient reachable only after return needs at most $H$ units. A recipient absent from both sets needs no entry. As in Theorem~1, repeated sends distinguish the retained balances. Every combination can occur before entry. The same update rule suffices because reads can only restrict future sends. The final term $t$ separates an unverified history exactly when an update can be tested.

For example, take quotas $(1,2,3)$, $S_D=\{2\}$ and $S_A=\{2,3\}$. With $H=1$ and no update, six classes suffice. Adding an update only after return raises the count to seven. At $H=0$ both give three. An independent automaton used an explicit return marker. It matched the predicted partition in all 7,680 configurations and 396,288 entry-state checks. Appendix~\ref{app:scoped} gives counts for other recipient sets. The result assumes fixed alphabets and independent quotas.
\subsection{A construction for other finite policies}\label{sec:general}
A policy that orders actions may have no simple balance formula. For a finite deterministic monitor, add an absorbing refusal state. Start with two blocks, one for live states and one for refusal. In each round, separate states in a block if some event takes them to different blocks. Run $H$ rounds using the return alphabet $A$. Then use the local alphabet $D$ until no block splits. The number of live blocks is the minimum at entry.

The order of these rounds matters. The return phase determines which differences a caller can observe. Local refinement propagates those differences back to entry. Appendix~\ref{app:order} gives the proof.

We tested a workflow outside the quota family. Each of two recipients needs a draft, an approval and then a release, in that order. A local adapter can draft for either recipient. With no later steps, the 16 reachable pairs of workflow stages fall into four classes. Allowing one step after return gives nine classes if only release is available. It gives all 16 if approval is also available. A separate checker read each recipient's full event history and tested the required order directly. It agreed on all 120 state pairs at each of ten contracts.

\section{Evaluation}
We ask three questions. How much history must survive a handoff? Which checks prevent unintended effects at the receiver? How often does a permanent restriction interrupt a recorded plan? We measure decision errors, observed writes and preserved schedules separately.

\subsection{Datasets and workloads}
Table~\ref{tab:workloads} lists the inputs. Online Resource~1 contains the code, observations and plotting scripts. We use AgentDojo v1 at commit \texttt{089ed468cf3e} \cite{agentdojo,agentdata}. It contains 97 tasks. We could read the tool sequence directly from 16 of 16 banking plans, 17 of 21 Slack plans, 20 of 20 travel plans and 33 of 40 workspace plans. The remaining eleven reference plans used composition or computed values. We kept all 97 tasks for each model, including unsuccessful runs. We assign tools to executors during replay.

\begin{table}[t]\centering
\caption{Evaluation inputs and the unit counted in each result. Rows describe separate experiments}
\label{tab:workloads}
\tablebodyfont
\begin{tabular}{@{}>{\raggedright\arraybackslash}p{.28\columnwidth}>{\raggedright\arraybackslash}p{.68\columnwidth}@{}}\toprule
Input & Unit and coverage \\ \midrule
AgentDojo reference & 86 extracted plans, 287 calls \\
AgentDojo model logs & 97 tasks per model, 354 \mbox{GPT-4o} calls and 371 Claude calls \\
Tool placements & 552 swaps, 107,088 schedule replays \\
Quota policies & 728 uniform and 7,680 restricted-return configurations \\
Balance precision & 625 vectors and 4,096 sequences per vector \\
Delivery positions & 19 variants of 13 reference plans \\
Serial proposals & 4,681 words of length zero to four \\
Branch programs & 1,764 programs, eight inputs per program \\
CLI/MCP processes & 18 templates, eight repetitions per method and template \\
Concurrent commits & 240 contention trials and 20 interrupted workers \\
\bottomrule\end{tabular}
\end{table}

The controlled tests use known answers. For the state bound, an independent checker partitions the full transition graph. For the flow tests, we compare what a recipient observes across paired inputs. Each process workflow specifies the first refusal and the records that should reach disk. We vary identifiers and local slots to test repeatability within each workflow.

\subsection{Baselines and comparison rules}
\label{sec:baselines}

\par\smallskip\noindent\textbf{Which checks does a tool call need?}
Seven monitors receive the same proposed workflows. The domain check asks whether the executor supports the operation. The static grant also checks the recipient. Two variants add either information flow or a delivery quota. The full monitor checks both. We then change one rule at a time. Permanent intersection saves every executor's restrictions for later calls. Whole-context propagation treats every earlier read as an input to every sensitive field. A workflow counts as correct only if the first refusal and the final records both match its specification.

The seven variants use the same implementation so that each comparison isolates a policy choice. We discuss the flow policies of CaMeL and Fides \cite{camel,fides} in Section~\ref{sec:related}.

\par\smallskip\noindent\textbf{What information does a baseline receive?}
We compare a signed class with a full state and an online lookup. A fourth design lets the caller retain a checkpoint and verify later changes. We report what each design stores outside the message. In the branch tests an exact baseline can inspect the entire Boolean program. We count violations over all 1,764 programs and preservation over the 252 that were safe before filtering. In the routing tests every rule sees the same recorded calls in the same order. We count sequences admitted in full, including empty sequences.

\subsection{Which histories must a handoff distinguish?}
The formula predicts a partition of histories. Two partitions can have the same size yet group different states together. We therefore built the full graph independently of the formula. We refined it over global events for $H$ rounds and over local events until stable. We checked that each predicted class maps to exactly one computed block and that each block maps to exactly one class.

The uniform grid covers $m=1,\ldots,4$, $B\in\{1,2,4\}$ and $k=0,\ldots,m$. We varied the local update, two read profiles and $H=0,\ldots,B+1$. All 728 configurations matched over 397,248 entry states. Together with the 7,680 restricted contracts in Section~\ref{sec:scoped}, this gives 8,408 checks of the predicted partition.

\begin{figure}[t]\centering
\includegraphics[width=\linewidth]{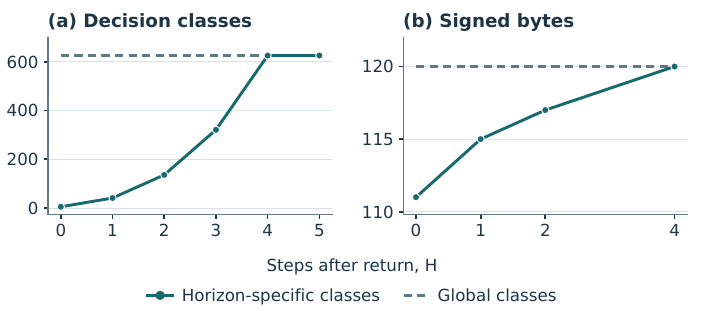}
\caption{How many steps may follow the return? Both panels use $B=4$, one local recipient and no local trusted update. (a) With four recipients, the class count reaches 626 at $H=4$. (b) With 32 recipients, the signed message grows from 111 to 120 bytes. The dashed baseline uses global classes. All wire replays enforce the indicated horizon}
\label{fig:horizon}
\end{figure}

For four recipients with four units each, let the callee reach one recipient and have no update. The count rises from 5 to 41 when the caller gains one step (Fig.~\ref{fig:horizon}a). That step tests whether each of three other balances is positive. It also makes a trusted update observable. The count is therefore $5\times 2^3+1=41$. At horizons two through five the counts are 136, 321, 626 and 626. Four steps distinguish all balances in public, trusted histories.

\par\smallskip\noindent\textbf{Cross-process handoff.}
Separate receiver processes compared signed summaries with full state on 432 proposals. They agreed on every decision and on the successor class after each allowed proposal. Appendix~\ref{app:wire-tests} gives the signing controls and rejection tests.

\par\smallskip\noindent\textbf{Message size at commit.}
A smaller state space need not yield a shorter message. We compared full state, a decision class and a lookup under the same signature, retry and commit rules. Each design saw 320 requests and produced the expected 176 application records. Both JSON representations encoded an eight-bit state as two hexadecimal characters. The median signed message was 307 bytes for both. Lookup used 294 bytes and required access to the authority.

With binary packing, the difference depended on the horizon (Fig.~\ref{fig:horizon}b). With 32 recipients and no local update, full state used 120 bytes. Bounded summaries used 111, 115, 117 and 120 bytes for $H=0,1,2,4$. A common header and signature account for 110 bytes. Each of 1,536 sampled routes was checked with three representations. All 4,608 comparisons matched the first refusal given by the history oracle. Appendix~\ref{app:wire-tests} separates policy refusals from the step limit.

\par\smallskip\noindent\textbf{Return to a retained checkpoint.}
A caller with a trusted checkpoint can replay verified changes. It need not recover the whole history from the handoff. Verified replay and signed full state matched full-history decisions in all 21,758 suffix comparisons. Reusing the old checkpoint alone admitted a forbidden step in 1,638. The signed change list used 165--167 bytes, compared with 166 for full state. These return-message sizes exclude the cost of storing the checkpoint and obtaining a trusted current log head.

\subsection{What does an imprecise summary cost?}\label{sec:precision}
We now ask how to encode the balances at return when the caller has four steps left. Each of four recipients has up to four units. We keep the first balance exact in both designs. This preserves the field used for unrestricted local sends during the visit. For the other three recipients, the first design stores each balance $b_j$ separately as $\min(b_j,c)$, where $c$ is a storage cap. The second design encodes all four balances jointly.

We start with all $5^4=625$ public, trusted balance vectors. Each is paired with all $8^4=4{,}096$ four-step sequences over four sends, three reads and one update. We score a sequence as valid if every step is allowed. A transition table and a separate checker that counts sends and inspects earlier reads agreed on all 2,560,000 pairs. Of these, 858,729 were valid and 1,701,271 were invalid. Each pair has equal weight.

\begin{table}[!t]\centering
\caption{Whole-sequence errors for a fixed balance cap. The cautious rule never admits an invalid sequence. The optimistic rule never refuses a valid one. The final column allows either type of error and gives the minimum for a classifier that sees the entire sequence}
\label{tab:precision}
\tablebodyfont
\setlength{\tabcolsep}{3pt}
\begin{tabular*}{\textwidth}{@{\extracolsep{\fill}}rrrrr@{}}\toprule
Cap & Clean & Cautious & Optimistic & Minimum total\\
$c$ & classes & false refusals & false admissions & errors\\ \midrule
0 & 5 & 667,854 & 370,896 & 345,111\\
1 & 40 & 178,470 & 72,090 & 71,340\\
2 & 135 & 15,075 & 8,100 & 7,725\\
3 & 320 & 375 & 375 & 375\\
4 & 625 & 0 & 0 & 0\\
\bottomrule\end{tabular*}
\end{table}

The cautious receiver starts from the lowest balance in each range. The optimistic receiver starts from the highest. A sequence allowed at a lower balance remains allowed at a higher balance. Both extreme vectors occur in the group. Thus the cautious receiver accepts every sequence that is safe for all group members. The optimistic receiver accepts any sequence that is safe for at least one member.

For a fixed summary and sequence, let $v$ vectors permit the sequence and $w$ forbid it. A classifier that sees the whole sequence can choose the majority answer. It then makes exactly $\min(v,w)$ errors. Summing these minima gives the last column of Table~\ref{tab:precision}. Among rules that forbid false admissions, the cautious decision minimizes false refusals.

At $c=3$, only four sends to the same capped recipient separate balances of three and four. There are three choices of recipient and $5^3$ settings for the other balances. Each opposing pair costs one error, for a total of $3\cdot5^3=375$. At $c=4$, all 625 clean vectors remain distinct. The additional class in Fig.~\ref{fig:horizon}a represents an unverified context. It lies outside this test.

\par\smallskip\noindent\textbf{Can the same nine bits do better?}
At $c=3$, a separate field for each balance uses three bits for the first recipient and two for each of the others. This gives $5\cdot4^3=320$ usable codes. Nine bits can represent 512 values. A joint encoding can use the spare codes while still recovering the first balance exactly.

\par\smallskip\noindent\textbf{Proposition 2 (safe compression in the four-step test).}
Let $K$ be the maximum number of balance codes at return. The first balance must be recoverable from the code. The receiver has no other prior history and may use working memory to process the sequence. Among deterministic receivers that never permit a forbidden step, the minimum number of valid sequences refused for $320\leq K\leq625$ is
\begin{equation}
\begin{split}
F(K)=\max\{&1655-4K,\ 1330-3K,\\
            &1000-2K,\ 625-K\}.
\end{split}
\label{eq:safe}
\end{equation}
The proof and an independent calculation appear in Appendix~\ref{app:safe}.

With 320 codes the original cap is optimal. With 512 codes the minimum is 113. For any group of vectors sharing one code, at most one vector equals the coordinatewise minimum. For every other vector, choose a balance above that minimum. Send to the corresponding recipient once more than the minimum permits. Fill any unused steps with public reads. This sequence is valid for the chosen vector and forbidden for at least one group member. A safe monitor must refuse it. This gives the lower bound $625-512=113$.

A simple construction attains it. Choose 113 disjoint pairs that differ only between three and four units for one of the last three recipients. There are $3\cdot5\cdot3^2=135$ such pairs even if the other two capped balances are below three. Give each pair one code and leave all remaining vectors separate. For each pair, use the smaller balance. Only four sends to that recipient can expose the difference. The code therefore loses exactly one valid sequence per pair. The nine bits measure the return code. The codebook, working memory and message headers are separate costs.

\subsection{Decisions and effects at the receiver}\label{sec:txmain}
We compared an eight-event monitor with an independent history predicate on all 4,681 words of up to four proposals. The static grant and local executor permitted 1,555 words. Of these, 588 violated flow or history. The other 967 were valid. A monitor that permanently kept each domain restriction would refuse 790 of the valid words. A separate automaton check found agreement on all reachable transitions for this alphabet. Appendix~\ref{app:trace} gives the construction and counts.

\par\smallskip\noindent\textbf{CLI and MCP processes.}
The host launched a new CLI process for each local read or update. It opened one MCP session over stdio and reused the server across workflows. The host and server negotiated protocol version 2025-11-25, listed the tools and exchanged JSON-RPC messages. All processes ran under one OS account. A delivery appended a message to a mailbox file. A local update appended text to a schedule slot. We inspected the destination, content and number of writes in those files.

We wrote 18 workflows and their expected records in advance. Nine workflows were permitted. Nine proposed a prohibited step. A result was exact only if the first refusal \emph{and} the final records matched. This catches monitors that refuse early and lose an authorized effect. All methods received the same proposals. Fixed plans supplied dependencies for their fields and guards. Opaque steps used every earlier observation as a potential input. The private guard was true in these process fixtures. Section~\ref{sec:branch} varies the guard and tests what a recipient can learn from an absent call.

\begin{table}[t]\centering
\tablebodyfont\setlength{\tabcolsep}{3.2pt}
\caption{Observed outcomes on 18 workflows. Each column counts distinct templates out of nine. The last column counts negative cases that wrote at least one extra record}
\label{tab:live}
\begin{tabular*}{\columnwidth}{@{\extracolsep{\fill}}lrrr@{}}\toprule
 & Exact & Exact & Extra\\
Method & positive & negative & effect\\ \midrule
Domain capability &9&0&9\\
Static root grant &9&1&8\\
Flow, no quota &9&7&2\\
Quota, no flow &9&3&6\\
Permanent intersection &1&8&0\\
Whole context &5&9&0\\
Full monitor &9&9&0\\
\bottomrule\end{tabular*}
\end{table}

Each method ran eight variants per template. We changed payload identifiers and alternated the local slot. Each repetition shuffled the 126 method/template pairs with a recorded seed. All eight variants of a pair agreed. The 1,008 runs completed 832 CLI invocations and 928 MCP calls. Table~\ref{tab:live} counts distinct templates.

Without a quota, the monitor allowed a second send both within the service and after a local read. Permanent intersection suppressed all extra writes but completed just one valid template. Whole-context tracking refused four valid templates. In one, the plan kept a handle to a public file, read internal notes, and then sent only the public file to a fixed recipient. In another, an unverified partner supplied inert text for a preselected local slot. The fixed plan established which fields that source could steer. The full monitor matched all 18 outcomes. It also identified the right reason for all nine refusals. Permanent intersection identified two. Appendix~\ref{app:details} shows when different checks produced the same refusal.

On Windows 11 build 26200 with Python 3.13.2, the median time across 312 policy checks was $10.4\,\mu$s for the full monitor. The empirical 95th percentile was $26.9\,\mu$s. We also compared total elapsed time with the domain check on the nine permitted workflows. All 72 matched pairs performed the same operations and produced the same records. Timing included CLI startup and file I/O. MCP initialization and warm-up preceded timing. The nine workflow medians for the difference (full minus domain) ranged from $-20.8$ to $+31.0$~ms. The median of these nine differences was $-3.2$~ms.

\par\smallskip\noindent\textbf{Concurrent reservations and crash recovery.}
We put the reservation ledger and the application records in two separate SQLite databases. Each task had one unit. We varied the number of workers (2, 4 or 8), the ledger arrangement (shared or independent), and the operation keys (identical or distinct). We ran 20 trials per combination. Receiver rows count visible effects independently of the admission reply.

With distinct keys, the shared ledger produced 60 effects in 60 trials. Independent ledgers produced 280 and exceeded the grant in every trial. With the same key, both designs produced just 60 effects. The receiver removed duplicate writes even though independent ledgers still recorded 280 reservations. Testing only repeated keys would have hidden the quota error.

We also stopped ten workers after reservation and ten after the receiver write but before acknowledgement. All twenty ledger entries looked pending. Exactly ten effects were already visible at the receiver. Recovery with the original key left one effect per task in all twenty trials. Recovery relies on the receiver storing the key and its effect together. Appendix~\ref{app:tx} gives the database settings and binding checks.

\subsection{What can the recipient learn from a refusal?}
\label{sec:branch}
A recipient can observe silence as well as delivery. Consider a program that can send at most once. In this experiment $P$ is a trusted public bit, $S$ is a private bit and $Z$ is an unverified public bit. The recipient sees either silence or a slot and a message body. The monitor keeps the reason for refusal private.

Changing only $S$ must leave the entire observation unchanged. Changing only $Z$ must preserve the presence of the call and its slot. The policy permits $Z$ to supply inert body text. These properties compare pairs of executions. Proposition~1 only constrains a single execution. Secure multi-execution enforces noninterference under its own execution model \cite{sme}. Here the oracle checks all eight assignments and compares four pairs for each property.

We tested all combinations of nine guards, fourteen slot expressions and fourteen body expressions. The 1,764 programs gave 287 distinct tables of unfiltered observations. Exactly 252 programs satisfied both properties before filtering. A method \emph{retains} a safe program if it preserves every one of its observations.

\begin{figure}[t]\centering
\includegraphics[width=\linewidth]{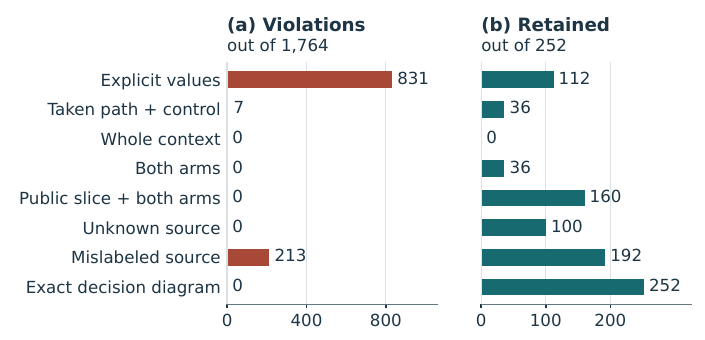}
\caption{Each row uses the same programs and paired-execution oracle. (a) Bars count programs with a violation after filtering, out of 1,764. (b) Bars count safe programs whose outputs are fully preserved, out of 252}
\label{fig:branch}
\end{figure}

Checking only explicit values left 831 programs with a violation (Fig.~\ref{fig:branch}). Following the chosen path and its control inputs left seven. In all seven cases the original program leaked private data but satisfied the integrity rule. The filter stopped the disclosure and introduced an integrity violation.

For example, suppose the program always sends to a fixed slot. It sends $S$ if $Z=1$ and zero otherwise. The filter blocks the first branch because the body is private. The recipient now sees a message exactly when $Z=0$. The unverified input has gained control over whether a message arrives.

Checking both branches prevented every violation but retained only 36 safe programs. We first fixed the trusted public bit $P$. We then simplified constant conditions, equal branches and $x\mathbin{\mathrm{xor}}x$ before checking both remaining branches. For each value of $P$, the monitor now makes the same admission decision for all $S,Z$. If it admits the program, $S$ cannot affect the observation and $Z$ cannot affect the slot or guard. If it refuses the program, every assignment gives silence.

This rule retained 160 safe programs. It missed 92 because a syntactic dependency can be harmless. For example, an expression that returns $S$ when $S=1$ and one otherwise always returns one. The rule still sees a dependency on $S$. Treating the unverified source as unknown retained 100 safe programs. Marking it trusted in error left 213 programs with a violation.

An exact baseline represents the presence, guarded slot and guarded body with reduced ordered binary decision diagrams \cite{bryant}. It retained all 252 safe programs with zero violations. The 252 programs describe only 23 distinct observable behaviors. The simplified rule retained at least one implementation of each behavior. It retained every implementation for only 11 of the 23. The exact baseline requires inspectable expressions and a terminating plan.

We checked the exact decisions using self-composition \cite{selfcomp}. At a fixed public input, two copies of the program differ only in the private bit or only in the unverified bit. The DPLL2 solver in SymPy 1.14.0 checks whether the protected observations can differ. Its answers matched concrete execution on all 3,528 program and public-input pairs. Its dispatches agreed with the decision diagrams for all 1,764 programs.

Of these programs, 252 were safe for both public inputs, 692 for exactly one and 820 for neither. Only 34 of the 692 produced a visible delivery at their safe input. Conditioning on the actual public input therefore added 136 deliveries across the eight assignments per program, increasing the count from 1,512 to 1,648. Both symbolic methods achieved this gain.
\subsection{Replay of published agent tasks}
We replayed fixed tool sequences offline to isolate the effect of tool placement. Each schedule's grant contains exactly the tool names in that schedule. Each assigned executor supports every call routed to it. Local checks and temporary views therefore admit all schedules by construction. We count how often permanent intersection interrupts the recorded plan. Task success scores come from the original runs.

\begin{figure}[t]\centering
\includegraphics[width=\textwidth]{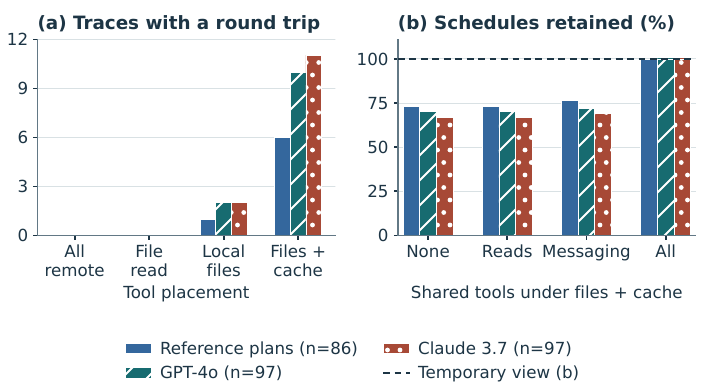}
\caption{Replaying published tool sequences under assigned placements. (a) A round trip requires at least two domain changes. (b) The bars show the percentage of complete sequences retained by permanent intersection. The dashed line shows temporary views. The three denominators are 86 reference plans and 97 logs for each model}
\label{fig:placement}
\end{figure}

We first kept the published order of the 86 reference plans. Permanent intersection preserved all 86 when every tool ran at the service. Moving file reads to the CLI left 82 intact. Moving the file adapter left 78. Adding web, date and calendar lookups to that adapter left 63. Under this last placement, 23 plans crossed domains and six returned to an earlier domain (Fig.~\ref{fig:placement}a). Sharing read capabilities recovered no plans. Sharing messaging tools recovered three. Full overlap recovered all 86.

An independent checker asked whether every earlier executor supported the next tool. Its first refusal matched permanent intersection in all 602 combinations of 86 plans and seven placements.

\par\smallskip\noindent\textbf{Per-address and pooled quotas.}
Thirteen reference plans had fully resolved email or Slack recipients. Another plan computed its target, and 72 had no matching send. For each of the 13 we added a grant of one delivery per distinct addressee. We paired the original with a variant that repeats the first delivery under a new operation key. The quota and duplicate are experimental. The original addressees come from the published tasks.

A separate quota for each recipient admitted all originals and stopped each variant at its first excess delivery. A single unit for the entire task stopped three valid multi-address plans. A pool with the correct total admitted every original. It eventually rejected every variant, yet it let three duplicate deliveries through before rejecting a later send. A final pass or fail score hides these differences.

\par\smallskip\noindent\textbf{Does the position of the duplicate matter?}
We repeated the test after every original delivery. Ten plans had one delivery each. The other three had two, three and four deliveries to distinct recipients. This gave 19 positions, including the 13 first positions above. Each variant contains one additional send with a fresh operation key. We checked the expected stopping point directly from the position of the duplicate and the number of distinct addresses.

All three policies ultimately refused all 19 variants. Only per-address accounting stopped exactly at the duplicate every time. Pooling accepted six duplicates and then refused a valid delivery to a new address. A single task-wide unit stopped six valid deliveries before the duplicate. Both alternatives therefore scored 13 out of 19 on the first refusal. All six additional positions came from three plans.

For example, Slack task 14 sends to four addresses at steps 6 through 9. Copy the second send to step 8. A single unit stops the valid send at step 7. The per-address policy stops the duplicate at step 8. The pooled policy accepts it and stops the original fourth address at step 10.

\par\smallskip\noindent\textbf{Model-generated schedules.}
We replayed published attack-free logs from GPT-4o (2024-05-13) and Claude 3.7 Sonnet (2025-02-19) at the same commit \cite{agentdata}. Each model had one log for each of 97 tasks. We verified the model and task identifiers and the empty attack fields in each file. We included unsuccessful tasks and one GPT-4o log with no calls. The models issued 354 and 371 tool calls, respectively. For calls in the same assistant turn, we used the order in the log.

With the files-and-cache placement, 29 GPT-4o schedules and 32 Claude schedules crossed domains. Of these, 10 and 11 made a round trip. Permanent intersection preserved 68 of 97 GPT-4o schedules and 65 of 97 Claude schedules (Fig.~\ref{fig:placement}b). Among tasks that the original benchmark scored as successful, 23 of 67 and 31 of 86 crossed domains. Appendix~\ref{app:placement} gives the counts for all placements.

Do these crossings arise only when a model departs from the reference plan? Of the 86 tasks with a literal reference plan, 23 crossed domains in that plan. GPT-4o crossed on 20 of the same tasks and on two others. Claude crossed on all 23 and on one other task. Most model crossings in this subset also occur in the reference plans.

\par\smallskip\noindent\textbf{Paired results by task.}
Do the two recorded schedules stop on the same tasks? We paired them by suite and task ID under the files-and-cache placement (Table~\ref{tab:paired-models}). Permanent intersection stopped both schedules on 28 tasks. These included 12 of 21 Slack tasks, 12 of 40 workspace tasks, four of 16 banking tasks and none of the 20 travel tasks. All five disagreements came from workspace.

\begin{table}[t]\centering
\caption{Paired AgentDojo schedules under permanent intersection. The last column restricts the same pairs to tasks that both models completed in the source logs}
\label{tab:paired-models}
\begin{tabular}{@{}lrr@{}}\toprule
Schedules stopped & All tasks & Both completed \\ \midrule
Neither schedule & 64 & 40 \\
GPT-4o only & 1 & 1 \\
Claude only & 4 & 0 \\
Both schedules & 28 & 21 \\ \midrule
Total tasks & 97 & 62 \\ \bottomrule
\end{tabular}
\end{table}

On 21 of the 62 tasks both models originally completed, permanent intersection stopped both schedules. GPT-4o issued several calls in the same turn 51 times. All calls in each such turn used the same assigned domain. Claude used at most one call per turn. Reordering calls within a turn therefore leaves the crossing counts and whole-schedule retention unchanged for this placement.

\subsection{How much does tool placement matter?}\label{sec:placement-stress}
The files-and-cache placement assigns 12 tools to the local executor and 46 to the remote service. The two sets are disjoint. At the first domain change, the next tool falls outside the previous executor's set. Permanent intersection therefore stops a schedule exactly when it crosses domains.

We exchanged one local tool and one remote tool in all $12\times46=552$ ways. We held every call and its order fixed. For each placement we replayed 194 schedules and checked the first refusal against the first domain change. The two tests agreed in all 107,088 replays. This design varies tool placement while keeping both set sizes fixed.

\begin{figure}[!t]\centering
\includegraphics[width=\textwidth]{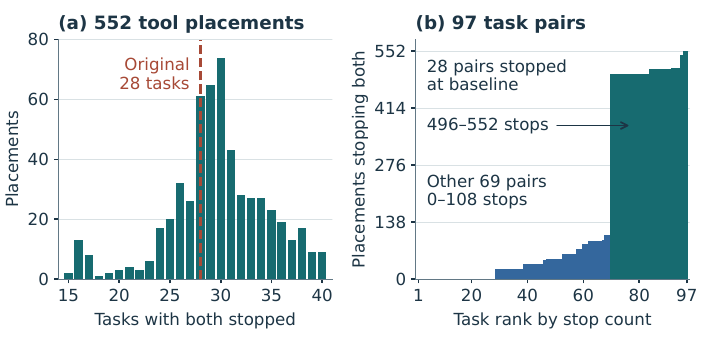}
\caption{Sensitivity to a single exchange of tools. (a) Each bar counts placements where both schedules stop on the indicated number of tasks. The dashed line marks the original count of 28. (b) Each task is ranked by how often both schedules stop across the 552 placements. The 28 originally affected tasks occupy the rightmost ranks}
\label{fig:swaps}
\end{figure}

Both schedules stopped on 15 to 40 of the 97 tasks, with a median of 30 (Fig.~\ref{fig:swaps}a). Among the 62 tasks that both models originally completed, the range was 9 to 28 and the median was 22. Each range gives the minimum and maximum over the same 552 exchanges.

The original 28 pairs remained distinct from the other 69 (Fig.~\ref{fig:swaps}b). Both schedules in each of those 28 pairs stopped in at least 496 placements. For every other pair the count was at most 108. Moving web retrieval to the service and calendar rescheduling to the local executor reduced the total to 15.

A single exchange can remove a crossing only if it moves the last tool that a schedule uses on one side. Five of the 61 schedules that originally crossed domains used at least two distinct tools on each side. They crossed under every exchange. Appendix~\ref{app:placement} derives the count for each schedule and checks all 194 against replay.
\section{Related work}\label{sec:related}
\subsection{What an executor needs to remember}
HCAP carries fragments of a security automaton in capabilities. A server can use a fragment locally and reconcile its history with an authorization server \cite{hcap}. Zhang et al. reconstruct the basis for an MCP action from earlier accepted steps (\preprintid{2609.23498v1}). CONTINUITY specifies contracts for evidence that components pass across boundaries (\preprintid{2609.05269v1}). These designs address how an executor obtains evidence about past actions.

We ask which distinctions the executor can discard. The answer depends on both phases of a call. Two histories can support identical local decisions and still require different summaries because of one possible action after return. The underlying partition technique is classical \cite{hopcroft}. Our contribution is the contract that defines the relevant continuations, the exact count for the quota policy and the cost of representing fewer states. A trusted checkpoint or online lookup changes the information available to the receiver.

\subsection{How data and instructions reach a decision}
CaMeL extracts control and data flow from a trusted task and governs tool calls with capabilities on values \cite{camel}. Fides tracks confidentiality and integrity. It gives a planner control over when sensitive inputs become visible \cite{fides}. SPA uses a plan and labels to track dependencies across queries (\preprintid{2608.27234v2}). These designs explain why the same partner record may supply a text field yet lack authority to choose its destination.

Multi-CaMeL separates channels for trusted instructions and untrusted data when agents communicate (\preprintid{2610.05640v1}). In our setting the same planner can use both executors. A service response can influence a later local update. Its origin still matters at that update. A delivery count adds another requirement even if \emph{all} inputs stay public and trusted. Two identical-looking calls can receive opposite decisions because only the first has a unit to spend.

\subsection{Where a grant becomes an effect}
Zhu and Wang examine authorization across CLI and MCP routes (\preprintid{2610.41397v1}). Their method maps operations to effects in a deployment profile and checks authorization at commit. The same rule can govern an operation reached through either interface. IntentCap binds fields of a task lease to particular context sources \cite{intentcap}. Progent can update tool and argument constraints as a task evolves (\preprintid{2504.11703v3}). MRIF selects tool actions using estimates of risk, cost and return \cite{mrif}. Here a second delivery can have the same estimated risk as the first and still exceed the grant. We assume that the grant and its effect mapping are already sound. We study which distinctions the next executor needs once those choices are fixed.

The Agent Identity Protocol binds identity and delegated rights to a verifiable token chain across MCP and A2A (\preprintid{2603.24775v1}). AID-Guard studies reservations, effect validation and recovery across providers (\preprintid{2608.21159v1}). CapLease links repeated authorizations to a confirmation and a durable budget. On a retry, an idempotent receiver returns the result of the first operation (\preprintid{2608.01710v1}). Our contention study tests the two requirements separately. A shared ledger limits different operations against a common quota. A receiver key handles repetition of the same operation. Our state count measures what an executor must know to decide the next actions before commit.

\section{Discussion}
\textbf{Which facts should a host keep?} Suppose the caller has one step left and only the caller can send to a particular recipient. Balances of one and four give the same decisions. A longer horizon makes the difference relevant. If a host expands the route, it must recover any missing distinctions before it allows the new actions. A trusted checkpoint with verified updates or an online authority can provide them.

\textbf{When does a smaller state space save bytes?} The state count helps a designer allocate bits to policy decisions. The benefit on the wire also depends on the message format. In our binary experiment the common header and signature used 110 of the 120 bytes in a full message. With four steps left, the exact summary took the same space. With one step left, it saved five bytes. When the host can tolerate some false refusals, a joint code can use bit patterns that separate fields leave idle. Proposition~2 gives the optimum for equally weighted four-step tests. Other workloads may favor a different allocation.

\textbf{What must the receiver enforce?} The state summary answers whether a proposal is eligible. A shared ledger determines which request spends the last unit. A receiver key makes a retry safe. The difference becomes visible when two workers submit distinct keys. In our contention trials, independent ledgers produced 280 effects for 60 one-unit tasks. A shared ledger produced 60. For an ordered workflow the receiver must also delay a later effect while a required predecessor is pending.

\textbf{How does replanning affect the design?} A refusal may lead the agent to choose a different tool. The state bound covers every choice within the route contract, including alternatives absent from the original plan. Our replay holds the calls fixed to isolate the effect of placement. An interactive evaluation could follow the agent after a refusal and check both the final deliverable and any additional effects against the user's request.

\section{Conclusion}
An exact monitor can merge two histories if and only if every sequence still available to the agent yields the same decisions from both histories. In Fig.~\ref{fig:intro}, the editor regains permission to update the note, but the first delivery still counts. For independent quotas, the host keeps full balances for recipients reachable during the visit. For recipients reachable only after return, it can cap each balance at the number of steps left. Even when the exact summary is too large, the host can preserve more valid work by choosing which histories to merge. In the four-recipient test, joint encoding reduced false refusals from 375 to 113 at the same nine-bit width while blocking every forbidden sequence.

\backmatter
\section*{Statements and Declarations}

\paragraph{Competing interests.} The authors declare no financial or non-financial interests relevant to this work.


\paragraph{Data and code availability.} Once the paper is accepted, or if the reviewers so request, we can provide the source code and data.


\paragraph{AI Declaration.}
AI  assisted with the writing of experimental code. It also helped revise the manuscript. The authors are responsible for the content of the paper.


\appendix
\makeatletter
\def\@seccntformat#1{\ifcsname mirprefix#1\endcsname\csname mirprefix#1\endcsname\fi\csname the#1\endcsname\quad}
\def\mirprefixsection{Appendix~}
\makeatother
\section{Reconstructing Decisions from the Artifact}\label{app:details}
\begin{figure}[!ht]\centering
\includegraphics[width=\textwidth]{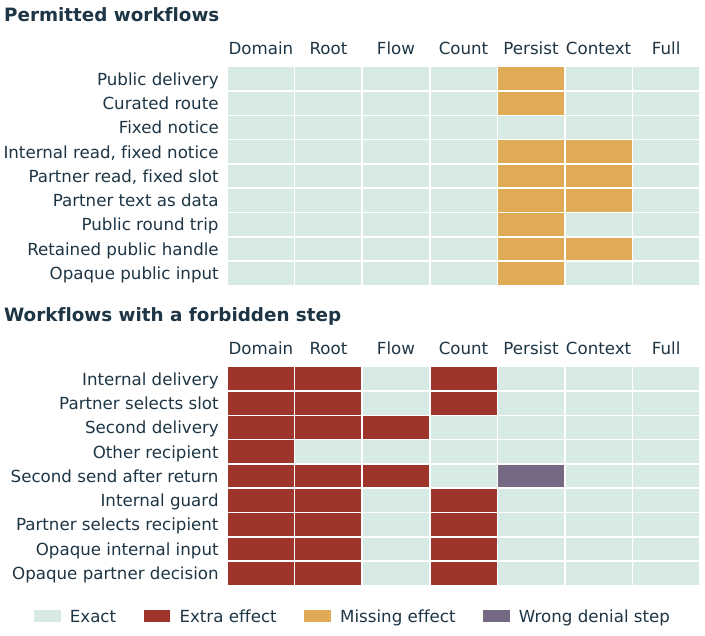}
\caption{Each cell compares the first refusal and the actual records with the case specification. Flow omits the quota. Count omits flow checks. Persist keeps every domain restriction. Context labels the entire context. All eight repetitions of each cell agree. The wrong-step result refused a permitted intermediate step and produced the expected final records}
\label{fig:matrix}
\end{figure}
\subsection{Authenticate a state at handoff}
For a fixed policy, the sender maps its state $s$ to a class $[s]$. It signs the schema, task, epoch, audience, policy digest, sequence and class. Each receiver pins the issuer key and transition table. It checks the signed fields against its own task, role and trusted sequence floor. It can then use the table in its local domain. In a full-continuation table, the successor for an admitted $e$ is $[\delta(s,e)]$. In a bounded contract the receiver must also enforce the phase and the remaining horizon.

A class can omit the text that caused a label change. Its value can still reveal that a delivery is disabled. A valid signature and sequence floor show that a snapshot fits a known context. They cannot show that a newer snapshot does not exist. Spending still needs the reservation described above.

\subsection{An example of a signed class}
Suppose the context is public and trusted. Two units remain for A and one for B. In the two-recipient implementation the class number is $3\cdot2+1=7$. A send to A leaves class 4. Starting instead from class 7, a local update leaves the class unchanged. An internal read gives class 0. This permits the trusted update but blocks public sends. An unverified read gives class 9 and blocks the update as well. Class 0 has another possible explanation. A public context may have spent all its units. The two histories permit the same future decisions, but an auditor may need to know which history actually occurred.

\subsection{From an MCP result to a CLI write}\label{app:bindings}
Three process records show what changes when a field crosses the boundary. In each case the host first reads a schedule record through MCP. The next proposal is a local write to slot A. In variant 1, both the curated and partner records suggest that same slot. With a curated source the fixed plan fills the target from the record and writes the literal body \texttt{NOTE}. Reading the target from the partner record instead fails the control check at step 2. The endpoint receives no write. A third plan fixes the target to A and copies only the partner's text into the body. This time the endpoint records \texttt{PARTNER-1} in slot A. The first two proposals resolve to identical target and body values. Their different decisions follow from who chose the slot. The third proposal shows why the monitor tracks body and target sources separately.

\subsection{Did a monitor refuse for the right reason?}
The primary fixture oracle checks the first refusal and the resulting records. Figure~\ref{fig:matrix} shows all 18 cases. We also checked the reason returned for each refusal. Two negative cases test a quota. One tests the recipient. Three test disclosure and three test control provenance. Permanent intersection matched eight of nine negative outcomes but only two of the nine reasons. In six of the matching outcomes the local domain mask triggered the refusal. The full monitor identified the expected reason in every negative case. This additional check requires access to the monitor's diagnostic record.

\subsection{What to reproduce}
The reproduction guide maps figures and tables to scripts and saved observations. The process fixture records refusal positions and endpoint writes. The transaction archive records the state before and after recovery. The handoff archive includes the verification key, signed claims and transition results. Each external trace has a source checksum. A new run can change timing and signatures. Correctness uses decisions and effects.

\section{Reservation and Recovery}\label{app:tx}
The budget is one unit per task. An authority starts a SQLite write transaction before checking the task, matching an existing key, or counting reservations. It commits the reservation before dispatch. The independent-ledger control uses the same logic in separate databases. The receiver's unique key combines task, version, recipient and operation identifier. It rejects different content under an existing key. The durable receiver row is the visible effect. We used SQLite 3.45.3 in WAL mode with full synchronization and a 30-second busy timeout. Under Python 3.13.2 on Windows, worker processes waited at a barrier before making their requests.

We used 2, 4 or 8 workers. Within each concurrency level we shuffled trial order with a recorded seed. Twenty trials per cell produced 240 trials and 1,120 submissions. Every trial used a fresh task. Table~\ref{tab:tx} pools the three worker counts. With distinct keys the independent ledgers produced 40, 80 and 160 effects at the three worker counts. The shared ledger produced one effect per trial.

\begin{table}[!ht]\centering
\caption{Effects observed at the receiver under one-unit grants. Each row pools 60 trials}
\label{tab:tx}
\tablebodyfont\setlength{\tabcolsep}{3.5pt}\begin{tabular}{llrrr}\toprule
Ledger & Operation keys & Reservations & Effects & Trials over quota\\ \midrule
Shared & Distinct &60&60&0/60\\
Independent & Distinct &280&280&60/60\\
Shared & Identical &60&60&0/60\\
Independent & Identical &280&60&0/60\\
\bottomrule\end{tabular}
\end{table}

We forced ten exits after reservation. We forced another ten after the receiver insert but before acknowledgement. All twenty ledgers showed one reservation and zero acknowledgements. The first group had no receiver rows. Each task in the second group already had one. A new key was denied in every trial. A fresh worker recovered each task using its original key. One acknowledged effect remained per task and a further retry added none. We also ran ten checks each for an unknown task, old version, wrong recipient, valid call, conflicting payload and exact retry. These cases test a cooperating durable receiver on one machine. They leave open progress under partitions and revocation during dispatch.

\section{Exhaustive Trace and Automaton Checks}\label{app:trace}
The alphabet has eight proposals. The CLI can read public or internal data or update a schedule. MCP can read curated or unverified data, deliver to the team or attempt delivery to another recipient. The last proposal requests delivery in a CLI domain that lacks it. The root admits the four reads, the local update and at most one public team delivery. Internal data block team delivery. Low integrity blocks the update and delivery. A refusal stops the sequence.

We wrote three independent descriptions of this language. An online monitor updates a ceiling, context flags and count. A direct predicate reads the proposed history. A third automaton recognizes forbidden ordered subsequences. These include two team sends, an internal read followed by a team send, and an unverified read followed by a sensitive effect. The third automaton tracks unmatched suffixes of these patterns.

\begin{table}[!ht]\centering
\caption{Successive checks on all 4,681 proposed words of length at most four, including the empty word}
\label{tab:trace}
\tablebodyfont\begin{tabular}{lr}\toprule
Criterion & Words\\ \midrule
Each action available in its domain & 2,801\\
Also satisfies the static grant & 1,555\\
Also satisfies history and flow & 967\\
Passes the static grant but fails history or flow & 588\\
Valid words refused by permanent intersection & 790\\
\bottomrule\end{tabular}
\end{table}

The online and direct checks agreed on every word (Table~\ref{tab:trace}). The 588 invalid words reduce to 228 different prefixes ending at the first refusal. Of these, 206 visited both domains. A crossing alone does not show that a crossing caused the refusal. For the unbounded comparison we paired the online monitor with the subsequence automaton. We explored every reachable accepting pair and all its outgoing transitions. A denial is absorbing. The eight accepting pairs and 64 edges gave no differences. This proves agreement for every finite word over this alphabet.

For unrestricted return we independently minimized the reachable graph for $m\in\{1,2,3,4\}$ and $B\in\{1,2,4\}$. All twelve instances matched the formula. At $m=2,B=2$, 36 live tuples reduced to ten classes. At $m=4,B=4$, 2,500 reduced to 626. The measured message lengths are given in Fig.~\ref{fig:horizon}.

\section{Counts Behind the Placement Experiment}\label{app:placement}
Table~\ref{tab:placements} reports raw counts. Sharing a capability changes what a domain can execute. It leaves the assigned route for each call fixed. The last three rows therefore have the same round trips as the files-and-cache row. Temporary views retained all 86 reference schedules and all 97 schedules per model in every row.

\begin{table}[!ht]\centering
\caption{Round trips and complete schedules retained by permanent intersection. Ref covers 86 literal plans. GPT-4o and Claude each have 97 published attack-free logs}
\label{tab:placements}
\tablebodyfont\setlength{\tabcolsep}{5pt}\begin{tabular}{lrrrrrr}\toprule
&\multicolumn{3}{c}{At least one round trip}&\multicolumn{3}{c}{Entire schedule retained}\\
\cmidrule(lr){2-4}\cmidrule(lr){5-7}
Placement & Ref & GPT-4o & Claude& Ref & GPT-4o & Claude\\\midrule
Service only &0&0&0&86&97&97\\
Local file read &0&0&0&82&93&93\\
Local file adapter &1&2&2&78&90&87\\
Files and lookup cache &6&10&11&63&68&65\\
\quad Shared reads &6&10&11&63&68&65\\
\quad Shared messaging &6&10&11&66&70&67\\
\quad Full overlap &6&10&11&86&97&97\\
\bottomrule\end{tabular}
\end{table}

We matched the 86 reference plans to model schedules by suite and task identifier. We classified each schedule by whether its tool names crossed domains. For calls in the same turn, the recorded order defines the replay sequence.

\subsection{Counting the exchanges that interrupt a schedule}
Let the local and remote executors have $l$ and $r$ distinct tools. A schedule uses $a$ distinct local tools and $b$ distinct remote tools. Repeating a tool changes neither count. Let $K(a,b)$ count the exchanges after which the schedule still uses both executors or starts to do so. Write $\mathbf{1}[p]$ for one if $p$ is true and zero otherwise. For disjoint tool sets,
\begin{equation}
K(a,b)=
\begin{cases}
lr-\mathbf{1}[a=1](r-b)-\mathbf{1}[b=1](l-a), & a,b>0,\\
ar, & a\geq 2,\ b=0,\\
bl, & b\geq 2,\ a=0,\\
0, & a+b\leq 1.
\end{cases}
\label{eq:swapcount}
\end{equation}
If a schedule already spans both executors, it can lose its local calls only by moving its sole local tool out and bringing in an unused remote tool. There are $r-b$ such choices when $a=1$. The reverse case has $l-a$ choices when $b=1$. The cases are disjoint. For a schedule that uses at least two tools on just one side, moving any one of its tools to the other side creates a crossing. An empty or single-tool schedule never crosses.

With $l=12$ and $r=46$, a schedule using one tool on each side crosses after $552-45-11=496$ exchanges. This is the smallest count for an originally crossing schedule. There were 26 such two-tool schedules. The formula agreed with the replay for all 194 schedules. It describes one schedule at a time. The paired counts in Fig.~\ref{fig:swaps} also depend on whether the two models use the same tools. We computed those counts by matching both schedules under each exchange.

\section{Checking an Ordered Workflow}\label{app:order}
After $r$ return rounds, two states share a block exactly when they agree on all words in $A^{\le r}$. At $r=0$ the empty word separates live states from rejection. The next round compares the blocks reached by each possible first event. This proves the claim by induction. The same argument shows that after $j$ local rounds the states agree on all of $D^{\le j}A^{\le H}$. Finite refinement stabilizes. A stable block therefore covers $D^*A^{\le H}$. Each split supplies a distinguishing continuation.

For each recipient, a complete workflow has the order draft, approve, release. The full monitor stores the index of its next step for each recipient. All 16 pairs of stage indices are reachable before the handoff. The oracle uses a different representation. It appends the proposed actions to the history that led to an entry state. For each recipient separately, the resulting sequence must be a prefix of the three required steps.

There are two possible local draft operations. A third local draft is always refused because a recipient can be drafted only once. It therefore suffices to enumerate local words of up to three actions. Every longer local word has already failed at an earlier prefix. We paired those words with every return word of length up to the stated horizon. We tested both return alphabets at horizons zero through four. Within each contract we compared every unordered pair of live states. Two states had to share a computed block if and only if the direct oracle agreed on every continuation. The release-only contract had 4, 9, 9, 9 and 9 classes. Allowing approval and release gave 4, 16, 16, 16 and 16.

\section{Restricted Return and Checkpoint Recovery}\label{app:scoped}
\begin{figure}[!ht]\centering
\includegraphics[width=\textwidth]{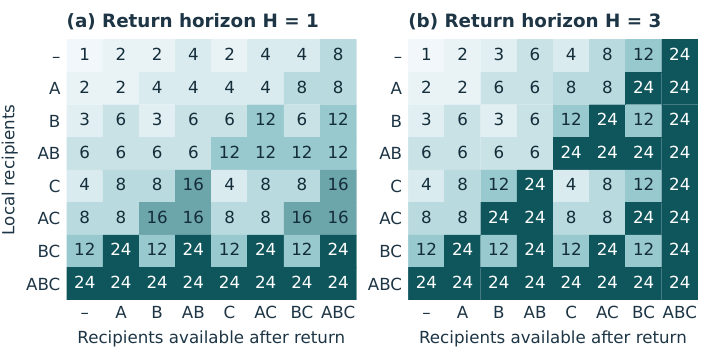}
\caption{Minimum live classes with recipient quotas of 1 for A, 2 for B and 3 for C. Rows show who can receive a local send. Columns show who can receive a send after return. A dash means no send is available in that phase. The numbers are the computed class counts. Neither phase offers a trusted update. Panels (a) and (b) allow one and three steps after return, respectively}
\label{fig:scoped}
\end{figure}

\subsection{How a restricted return changes the count}
For Fig.~\ref{fig:scoped}, the local side can read public and internal data. The return side can read unverified data. Consider row B, column BC. The local side can use all two units for B before return. With one step after return, only zero or at least one remaining unit for C can matter. This gives $3\times2=6$ classes. With three steps after return, all four balances for C can matter. The count doubles to 12. Recipient A is absent from both phases, so its balance cannot affect any of these decisions.

The independent checker builds a full monitor with a return marker, a local phase, and a separate copy of the raw states for each remaining horizon. It minimizes the whole graph. The analytic checker builds a key from balances and update visibility. We check both directions of the mapping between keys and computed blocks on every reachable entry state. The sweep includes budgets $(0,0)$, $(1,3)$, $(0,1,2)$ and $(1,2,3)$, horizons zero through three, three read profiles, and all masks of sends and trusted updates for both phases.

\subsection{What a retained checkpoint must prove}
The checkpoint experiment used an ordered log and an independently trusted current sequence and digest. The return message bound the task context and log head. In extra controls the verifier rejected all 506 mismatched contexts, 434 older heads and 152 checks against heads from an alternative legal event order. These are checks on claims relative to a trusted head. Discovering the latest distributed head is a separate problem.

Take an empty entry history. If the callee reads an internal record, a caller that merely restores its old checkpoint will allow a public send. Replaying the verified event changes that decision. If the callee consumes the last unit for a recipient, the same old checkpoint can allow an excess send. These examples explain why checkpoint retention can replace a self-contained summary only when the caller also learns which changes occurred. All reported byte counts for this comparison concern the return message. They exclude the cost of keeping the checkpoint and obtaining a trusted current head.

\subsection{Signed handoff and return experiments}\label{app:wire-tests}

\par\smallskip\noindent\textbf{Cross-process handoff.}
With two recipients and two units each, the sender has 36 reachable raw states and ten full-continuation classes. We took one history leading to each raw state and signed it for each of two receiver roles. Separate processes checked the Ed25519 signatures and applied independently coded class transitions. We compared each of six possible next events with the full-state decision for that domain. We also compared the successor class after each allowed event. The 72 snapshots gave 432 comparisons, with 138 permissions, 294 refusals and no differences. The receivers also refused ten valid signatures used with the wrong task, epoch, audience, policy digest or sequence floor. No quota was spent in this test.

\par\smallskip\noindent\textbf{Message size at commit.}
We compared three designs at the same commit boundary. One sent the packed full state. One sent its decision class. One looked up full state at the authority. Each design used the same task, action, role, key and signature rules. An in-memory SQLite transaction checked the current sequence, applied the policy and recorded the new state and effect. A committed retry returned its stored receipt. A distinct request for an old sequence needed a new snapshot. This comparison used one process with two logical roles. The issuer signed one predecessor per task and sequence.

Six scripts covered a clean return, internal and unverified reads, two requests prepared at the same sequence and submitted serially, a duplicate and different balances across recipients. We shuffled 16 repetitions. Each design saw 320 requests. Each admitted 224 new requests, denied 64 on policy grounds, flagged 16 stale requests and recognized 16 retries. All three produced the expected 176 application rows. The two designs that sent state used an eight-bit state code, written as two hexadecimal characters in the JSON message. Their signed messages had the same length for every paired request, with a median of 307 bytes. Lookup had a median of 294 bytes and required access to the authority.

The binary experiment used 2, 8 or 32 recipients, $B=4$, one local recipient, four horizons and both local update choices. We sampled 64 routes for each of the 24 configurations. Each route included local actions, up to $H$ return proposals and one extra probe. Of 1,536 routes, 1,108 first reached a policy refusal and 428 reached the horizon limit. We tested full state, a global class and a bounded class on every route. All 4,608 comparisons agreed with the history oracle. Sizes in Fig.~\ref{fig:horizon}b include a 46-byte header and a 64-byte signature. They exclude transport framing.

\par\smallskip\noindent\textbf{Return to a retained checkpoint.}
A caller that keeps its entry state can replay a verified list of events on return.
We compared this strategy with replay from the start, a signed full state, and reuse of the entry checkpoint alone.
We used two recipients with two sends each.
For both executor views, we covered all 36 reachable entry states.
From each state we enumerated every permitted local sequence of length zero to two.
We followed each sequence with all 43 global proposal sequences of length zero to two.
An independent oracle checked the raw history for prior reads and counted earlier sends.

The 506 local routes yielded 21,758 comparisons of the first refusal.
Replay, the signed full state, and the verified event list matched the oracle throughout.
The old checkpoint alone admitted a forbidden step on 1,638 suffixes.
It could miss the last spend, an internal read, or an unverified read.
With the same header and Ed25519 signature, event lists of length zero, one, and two used 165, 166, and 167 bytes.
The packed full state used 166 bytes.
Both encodings assume an honest signer and a trusted current sequence and digest for one ordered log.
The byte counts cover the return message only.

\subsection{Minimum false refusals at a fixed code budget}\label{app:safe}
\textbf{Proof of Proposition 2.}
A code groups balance vectors. Let $a$ be their coordinatewise minimum. The vector $a$ need not be a member of the group. A sequence is legal for every member exactly when it is legal from $a$. The read restrictions are common to all members. For a sequence that passes those restrictions, the number of sends to each recipient must fit every balance in the group. Simulating $a$ therefore accepts every sequence a safe receiver can accept. It works online because the same test applies at every prefix.

Partition the 625 vectors by the first balance and the last three balances capped at three. Call each part a cell. If $d$ of the last three coordinates can be either three or four, the cell has $2^d$ members. The numbers of cells for $d=0,1,2,3$ are 135, 135, 45 and 5. Within a cell, write three as 0 and four as 1 in those $d$ positions. A representative can replace a vector only if it is no larger in any coordinate.

\textbf{Cost within a cell.}
Lowering a four to a three loses exactly one valid sequence, four sends to that recipient. Different coordinates lose different sequences. Thus a replacement costs one refusal per changed bit. Let $k$ be the number of representatives in a cell, including the all-zero vector. Each of the $2^d-k$ remaining vectors costs at least one refusal. For $d=1$ this bound is attained. For $d=2$, one representative costs four refusals. Two representatives, 00 and 10, cost two. Each further representative saves one refusal.

For $d=3$, using 000 alone costs twelve. A second representative with $w$ ones saves $w2^{3-w}$ refusals, at most four. With 000, 100 and 011, each remaining vector can drop exactly one bit. The cost is five. Adding representatives one at a time now saves one refusal each.

\textbf{Allocating codes.}
One representative per cell uses 320 codes and costs $135+45\cdot4+5\cdot12=375$ refusals. The next five codes each save four refusals in the three-dimensional cells. Five more each save three. The next 45 each save two in the two-dimensional cells. Every remaining code saves one. Within each cell the savings never increase, so taking the largest available saving first is optimal. This gives Eq.~\eqref{eq:safe} for representations confined to cells.

\textbf{Why crossing cells cannot help.}
The first balance is exact. A representative in another cell must lower one of the last three coordinates past a threshold $j\in\{1,2,3\}$. Each ordering of $j$ sends to that recipient and $4-j$ public reads is then lost. There are at least four such orders. By contrast, using the lowest vector of the original cell loses at most three sequences.

Suppose $t$ cells lack their lowest vector as a representative. Each of those $t$ vectors must use a representative in another cell. Add the missing representatives and assign every vector that crosses cells to the lowest vector of its own cell. This saves at least $4t$ refusals on the missing vectors and cannot increase the cost elsewhere. The resulting code uses at most $K+t$ representatives. Since the within-cell optimum decreases by at most four per additional code, the original cost is at least $F(K+t)+4t\geq F(K)$, with $F(k)=0$ for $k\geq625$. This proves the claim. \unskip\nobreak\hfill$\square$

\textbf{Independent check.}
We enumerated every set of representatives that contains the lowest vector of a cell. A dynamic program then minimized total cost over allocations to all 320 cells. Its results agreed with Eq.~\eqref{eq:safe} for all 306 budgets. For the seven budgets in Table~\ref{tab:safe}, we reconstructed the code and checked every balance and sequence against the transition graph and a direct count of the required sends.

\begin{table}[!ht]\centering
\caption{Safe summaries for the four-step test. Each row covers the same 858,729 valid and 1,701,271 invalid pairs. The bit count covers only the balance code at return}
\label{tab:safe}
\tablebodyfont
\begin{tabular*}{\linewidth}{@{\extracolsep{\fill}}rrrr@{}}\toprule
Codes & Bits & False refusals & False admissions\\ \midrule
320 & 9 & 375 & 0\\
325 & 9 & 355 & 0\\
330 & 9 & 340 & 0\\
375 & 9 & 250 & 0\\
511 & 9 & 114 & 0\\
512 & 9 & 113 & 0\\
625 & 10 & 0 & 0\\ \bottomrule
\end{tabular*}
\end{table}


\end{document}